\documentclass[conference]{IEEEtran}
\IEEEoverridecommandlockouts
\usepackage[T1]{fontenc}
\usepackage{times}
\usepackage[numbers]{natbib}
\usepackage{amsmath,amssymb,booktabs,graphicx,multirow}
\usepackage[bookmarks=true,hidelinks]{hyperref}
\usepackage{tikz}
\usepackage{stfloats}
\usepackage{tcolorbox}
\usetikzlibrary{arrows.meta,positioning,fit}
\newcommand{\method}{\textsc{PREFER}}

\title{\fontsize{21}{25}\selectfont Where There's a Preference, There's a Way:\\Embodiment-Aware, Language-Guided Off-Road Planning}

\hypersetup{pdftitle={Where There's a Preference, There's a Way: Embodiment-Aware, Language-Guided Off-Road Planning}}
\hypersetup{pdfauthor={Pranay Meshram, Jillian Manjarrez Guerrero, Chengxi Luo, Souma Chowdhury, Chen Wang, Ehsan Esfahani, Karthik Dantu}}
\author{\IEEEauthorblockN{%
\href{https://openreview.net/profile?id=~Pranay_Meshram1}{Pranay Meshram}\textsuperscript{1},
\href{https://openreview.net/profile?id=~Jillian_Manjarrez_Guerrero1}{Jillian Manjarrez Guerrero}\textsuperscript{1},
\href{https://openreview.net/profile?id=~Chengxi_Luo1}{Chengxi Luo}\textsuperscript{1},\\
\href{https://openreview.net/profile?id=~Souma_Chowdhury1}{Souma Chowdhury}\textsuperscript{2},
\href{https://openreview.net/profile?id=~Chen_Wang2}{Chen Wang}\textsuperscript{1},
\href{https://openreview.net/profile?id=~Ehsan_Esfahani1}{Ehsan Esfahani}\textsuperscript{2}, and
\href{https://openreview.net/profile?id=~Karthik_K_Dantu1}{Karthik Dantu}\textsuperscript{1}}%
\thanks{All authors are with the University at Buffalo, The State University of New York, Buffalo, NY 14260, USA.}%
\thanks{\raggedright\textsuperscript{1}\textbf{Department of Computer Science and Engineering}\newline%
Pranay Meshram, Jillian Manjarrez Guerrero, Chengxi Luo, Chen Wang, and Karthik Dantu\newline%
\{\href{mailto:pranaywa@buffalo.edu}{pranaywa},
\href{mailto:manjarre@buffalo.edu}{manjarre},
\href{mailto:cluo5@buffalo.edu}{cluo5},
\href{mailto:cwx@buffalo.edu}{cwx},
\href{mailto:kdantu@buffalo.edu}{kdantu}\}@buffalo.edu}%
\thanks{\raggedright\textsuperscript{2}\textbf{Department of Mechanical and Aerospace Engineering}\newline%
Souma Chowdhury and Ehsan Esfahani\newline%
\{\href{mailto:soumacho@buffalo.edu}{soumacho},
\href{mailto:ehsanesf@buffalo.edu}{ehsanesf}\}@buffalo.edu}}

\begin{document}
\maketitle
\begin{abstract}
After a storm, an operator asks a robot to avoid a waterlogged meadow on its way to a damaged culvert. The same detour can be slower or riskier for a wheeled robot than for a quadruped. To choose between crossing the meadow and taking the detour, our language-guided planner \method{} (Preference-conditioned Reasoning over Embodiment Features for Efficient Routing) weighs the operator's local terrain preference against whole-route objectives, such as minimizing travel time for the intended robot. It learns how to score routes from alternatives for each request, without optimal demonstrations.

How much a detour can improve on the shortest traversable route depends on the instruction and the available terrain. We introduce Corridor-Bounded Intent Regret (CBIR) to measure how much of the improvement available among sampled routes a plan leaves unrealized, and Response to measure how often it captures a meaningful share. Across 6,240 requests on six diverse maps, \method{} had near-zero mean regret and met the Response criterion on about 94\%, compared with 83\% for the strongest external baseline. Routes planned for the wrong robot still followed local terrain preferences about as well, but were less effective at meeting the intended robot's time or risk goals. For instructions combining terrain preferences with time or risk, this mismatch increased modeled intent regret twice as much when the models ranked different reference routes first as when they agreed. Even with the same terrain preferences, giving travel time higher priority yielded routes that were faster to drive in digital twin simulation. Ten experts each ranked five anonymized routes in ten of 25 scenarios. Their rankings favored the lower-regret route in 90\% of comparisons involving \method{}.
\end{abstract}

\section{Introduction}

An operator tells an off-road robot to avoid forest. Traversability models identify where it can drive~\citep{fan2021step,meng2023terrainnet,capezzuto2026cat,guo2026rbtrg,chen2026latranav}. For a traversable crossing, the planner must decide how the instruction affects its use. Preferences condition costmaps~\citep{mao2025pacer,mao2025spacer}, while language guides costmaps~\citep{rana2026overseec} or masks~\citep{wang2026pathpainter}.

\begin{figure}[!t]
\centering
\includegraphics[width=\columnwidth,trim={0 0pt 0 0},clip]{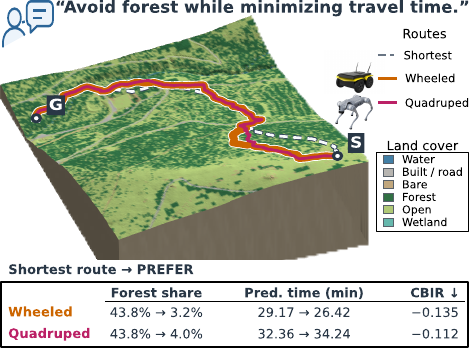}
\caption{Same instruction and endpoints on RoboNav map A. Each solid route illustrates one trade-off against the shortest route (dashed). Forest share falls to 3.2\% for the wheeled robot, saving 2.75 predicted minutes, and to 4.0\% for the quadruped, costing 1.88 minutes. Negative CBIR means lower instruction cost than the best sampled reference.}
\label{fig:operator}
\end{figure}

\textbf{We question this split.} Two robots can cross forest or detour. An operator asks both to \emph{avoid forest and minimize travel time}. How much delay is avoiding forest worth? This unspecified trade-off between feasible routes is the \emph{murky middle}. A hard mask forbids crossing at any delay. A fixed penalty prices crossing before considering the robot's detour cost. In Fig.~\ref{fig:operator}, both reduce forest exposure, but the wheeled robot saves predicted time and the quadruped takes longer.

\method{} balances terrain preferences and whole-route objectives by grounding clauses in terrain regions and combining them with calibrated robot consequences to learn edge costs. Operators can inspect consequences, revise priorities, and replan.

Terrain exposure is measurable from the map, while its time and risk consequences depend on the robot. Establishing which preferences transfer would identify where robot calibration is needed when deploying language-guided planning across platforms. We test this in \method{} under shared traversability limits. Section~\ref{sec:discussion} proposes field validation and an operator study.

\noindent\textbf{Hypothesis and predictions.} We hypothesize that, for the same instruction and feasible routes, using the wrong robot's context degrades attainment of whole-route objectives more than adherence to local terrain preferences. We compare routes planned with each robot's context using the same map, start, goal, instruction, and allowed terrain connections.

\noindent\textbf{P1. Does embodiment matter?} Using the other robot's context should raise intent regret under the intended robot's model.

\noindent\textbf{P2. When does the wrong robot context hurt most?} Regret should rise more when the contexts favor different routes.

\noindent\textbf{P3. Which clauses suffer most?} On the same mixed-instruction routes, we expect swapping or sharing contexts to raise whole-route regret more than local regret.

\noindent\textbf{P4. Does perceived alignment improve?} We expect experts to report better alignment with their terrain, time, and risk priorities after interactive replanning. Section~\ref{sec:discussion} describes the planned tests.

\noindent We make three contributions.
\begin{enumerate}
\item \textbf{PREFER}, combining grounding and robot consequences to learn route costs from alternatives without optimal demonstrations~\citep{botros2024regret}.
\item Evidence that wrong robot context harms modeled whole-route objectives more than terrain preferences.
\item \textbf{CBIR and Response}, measures of improvement relative to sampled routes, assessed against blinded expert rankings.
\end{enumerate}

\section{Method}
\label{sec:method}
\begin{figure*}[t]
\centering
\includegraphics[width=\textwidth]{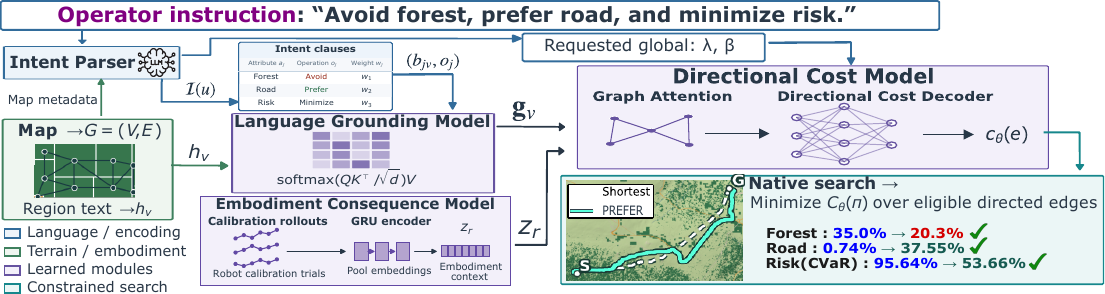}
\caption{\method{} balances terrain preferences and whole-route risk to plan the solid route. Qwen parses the instruction, and the Language Grounding Model binds clauses to regions. Robot context $z_r$ and traversal estimates inform edge costs. Here the risk clause activates the global cost correction. The dashed route is the shortest traversable path.}
\label{fig:framework}
\end{figure*}

\method{} returns a path from start to goal (Fig.~\ref{fig:framework}). Its Directional Cost Model (DCM) scores each directed edge using the grounded terrain preferences and the predicted traversal consequences for the intended robot. Search combines these costs over the path.

\subsection{Planning Problem and Terrain Representation}
Given a terrain map $M$, start $s$, and goal $g$, the planner finds the lowest-cost route using instruction $u$ and calibration context $z_r$ for embodiment configuration $r$.

For \emph{avoid forest}, pixel-wise grounding repeats similar features across a patch. Cells in square grids~\citep{ferguson2006field}, hexagonal grids~\citep{duszak2021hexagonal}, and adaptive quadtrees~\citep{zhang2025hybridmap} can straddle a forest boundary. AMRA*~\citep{saxena2022amra} searches across resolutions, which by itself does not identify forest patches. Boundary-seeded decomposition~\citep{meshram2026clear} follows land cover, but enforcing convexity can split a connected patch. We use HOPHY~\citep{meshram2026hophy} because its graph $G=(V,E)$ exposes connected terrain regions and their adjacencies for grounding and corridor search without requiring convexity. A route $\pi$ follows directed edges $e$ of length $\ell_e$ on the native raster from $s$ to $g$. Both robots share hard uphill and cross-slope limits in the benchmark, with risk treated as a soft cost.

The shortest traversable route $\pi_0$ on the native graph has length $L_0$. The search corridor $\mathcal C$ contains every region intersecting a band centered on $\pi_0$. An eligible edge is a traversable native edge with both endpoints in $\mathcal C$.

\subsection{Embodiment Consequence Model}
The Embodiment Consequence Model (ECM) uses 5--50\,m MuJoCo rollouts~\citep{todorov2012mujoco} spanning terrain, payloads, and speeds. For calibration rollout $i$ of $N$, a gated recurrent unit (GRU) summarizes its last valid and occupancy-weighted mean states as $\eta_i$. The terrain-gated encoder $f_e$ combines $\eta_i$ and rollout statistics $x_i$. Projection $f_c$ and sigmoid $\sigma$ map the mean embedding to
\begin{equation}
z_r=\sigma\!\left(f_c\left[\frac{1}{N}\sum_{i=1}^{N}f_e(x_i,\eta_i)\right]\right)\in[0,1]^{32}.
\end{equation}

Before planner adaptation, we jointly train the encoder and decoder on disjoint context and target trials. Losses include squared error on log completion time, Bernoulli negative log-likelihood and Brier loss for noncompletion, and auxiliary outcome and one-second telemetry prediction. The frozen decoder maps $z_r$ and directional terrain features to time density $d_T(e)$, risk density $\nu_e$, and positive mechanical work, all per metre. Given noncompletion probability $p_{50}(e)$ for a homogeneous 50\,m traverse, $\nu_e=-\log(1-p_{50}(e))/(50\,\mathrm{m})$. Route time is $T(\pi)=T_0+\sum_{e\in\pi}\ell_e d_T(e)$, where startup time $T_0$ depends on the start and embodiment. Route risk is $\sum_{e\in\pi}\ell_e\nu_e/\sum_{e\in\pi}\ell_e$. Calibration provides $z_r$ for new configurations within a trained family.

\subsection{Language Grounding Model}
The Intent Parser uses Qwen3-VL-4B-Instruct and map metadata to parse $u$ into $n_u$ clauses $\mathcal I(u)=\{(a_j,o_j,w_j)\}_{j=1}^{n_u}$ with attribute $a_j$, operation $o_j$, and weight $w_j$. For a surface clause, $a_j$ selects a map label. Its binding $b_{jv}$ records the surface fraction in region $v\in V$, map-wide presence, and minimum, median, and maximum friction and roughness for that surface with validity flags. Non-surface clauses use zero bindings. Search drops surface clauses absent from all eligible edge sources and returns $\pi_0$ if none remain. Scoring uses the original clauses.

To vary the trade-off, assign total weight $\lambda\in[0,1]$ to time and risk, with fraction $\beta\in[0,1]$ on time. Their weights are $\lambda\beta$ and $\lambda(1-\beta)$. Local clauses share $1-\lambda$ in proportion to their original weights.

A frozen encoder embeds clause text and region descriptions (dominant land cover and mean elevation, grade, roughness, and friction). Catalogue surfaces use the mean of pooled \emph{prefer} and \emph{avoid} embeddings. Let $T_j$ contain the token embeddings of clause $j$ and $h_v$ encode region $v$ and its endpoint-relative geometry. For \emph{avoid forest}, the binding $b_{jv}$ gives the forest fraction even in a mostly grassy region. The shift $\delta_{jv}=f_b(b_{jv},o_j)$ conditions the region query. Multihead attention (MHA) uses $T_j$ as keys and values. Over retained clauses $j$, the residual update $F$ gives the grounded region feature
\begin{align}
 y_{jv} &= \operatorname{MHA}(h_v+\delta_{jv},T_j,T_j)+\delta_{jv},\\
 \mathbf g_v &= \frac{\sum_j w_j\bigl(y_{jv}+F(y_{jv})\bigr)}{\sum_j w_j}.
\end{align}

\subsection{Directional Cost Model and Search}
The DCM combines the regional feature $\mathbf g_v$ with $z_r$ and ECM predictions through embodiment attention and feature-wise affine modulation (FiLM). Graph attention exchanges features across adjacent regions. For edge $e$, $x_e$ collects directional features and consequences, and $r_e,p_e$ are region and pixel logits. The instruction embedding $\bar t_u$ is shared across regions and averages pooled whole-route clause embeddings by weight. Their share of retained weight, $\rho_u$, both conditions the learned correction $f_g$ through $\kappa_u=(\bar t_u,z_r,\rho_u)$ and scales its output. For local-only instructions, $\bar t_u=0$ and $\rho_u=0$, disabling this correction. With embodiment correction $f_0$ and model parameters $\theta$, the edge cost density is
\begin{equation}
 c_\theta(e)=0.01+\operatorname{softplus}\!\left(r_e+p_e+f_0(x_e)+\rho_u f_g(x_e,\kappa_u)\right).
\end{equation}
The default search minimizes $C_\theta(\pi)$ over eligible routes with soft terrain penalty $m(e)=1+2[1-p_{\mathrm{trav}}(e)]$. The learned grade score $p_{\mathrm{trav}}(e)$ is the sigmoid of the smaller fitted affine score on standardized uphill and cross-slope grades.
\begin{equation}
 C_\theta(\pi)=\sum_{e\in\pi}\ell_e\,m(e)c_\theta(e).
\end{equation}

\subsection{Learning from Multiple Reference Routes}
For each map, embodiment, and endpoint pair, the training bank $\mathcal B$ contains the anchor $\pi_0$ and distinct routes found by searching individual objectives and fixed or seeded mixtures. Let $A_a(\pi)$ be a route attribute, such as the fraction of route length in forest. We normalize it by its bank minimum $l_a$ and range $\Delta_a$ as $\widetilde A_a(\pi)=(A_a(\pi)-l_a)/\max(\Delta_a,10^{-8})$. The instruction cost is
\begin{equation}
 J_u(\pi)=\sum_{j\in\mathcal J_u}\bar w_j s_j\widetilde A_{a_j}(\pi).
\end{equation}
Over available clauses $\mathcal J_u$ with $\Delta_{a_j}>10^{-8}$, $\bar w_j$ is the normalized clause weight and $s_j$ is $+1$ for minimize or avoid and $-1$ for maximize or prefer. An empty set gives $J_u(\pi)=0$.

The inherited planner learns language grounding from bank routes and search-returned alternatives. Its global-head training combines pairwise ranking, expected route utility, a search-route hinge, dominance penalties, and preservation of parent costs. The targets account for clause deficits relative to the best bank values. Development selection scales the surface-fraction input to the binding projection by $1.5$. For adaptation to the GRU context, let $J_u^*=\min_{\pi\in\mathcal B}J_u(\pi)$ be the best bank cost and $D_u=J_u(\pi_0)-J_u^*$ the improvement it shows over the anchor. We use stabilized regret $R_{ui}$ and target cost $U_i$ for route $\pi_i$, with regularizer attributes $\mathcal A_{\mathrm{reg}}=\{\mathrm{time},\mathrm{risk},\mathrm{distance}\}$,
\begin{align}
 R_{ui}&=\frac{J_u(\pi_i)-J_u^*}{\max(D_u,0.05)},\\
 U_i&=\operatorname{asinh}(R_{ui})+
 0.15\!\sum_{a\in\mathcal A_{\mathrm{reg}}}
 \operatorname{asinh}\bigl(\widetilde A_a(\pi_i)\bigr).
\end{align}
We score all 21--40 routes per bank, including the anchor. With $\mu_{\mathcal B}$ the mean learned density over distinct bank edges, the model scores each route before applying the search multiplier $m(e)$,
\begin{equation}
 E_i=\frac{\sum_{e\in\pi_i}\ell_e c_\theta(e)}
 {L_0\max(\mu_{\mathcal B},10^{-8})}.
\end{equation}
Within each bank, $q=\operatorname{softmax}(-U/0.2)$ gives target route probabilities and $p=\operatorname{softmax}(-E/0.1)$ gives the model probabilities. Minimizing $D_{\mathrm{KL}}(q\|p)$ updates only the embodiment modulation and consequence-cost residual. These whole-route comparisons teach edge costs that guide search for new routes without a reference bank.

\section{Evaluation}
\label{sec:eval}

\subsection{Experimental Design}
We train on eight $1024^2$-pixel windows of the RoboNav terrain map~\citep{robonavDataset} and test on six diverse held-out maps A--F ($2048^2$ or $2560^2$ pixels at 0.5\,m). Training and testing use Jackal (1\,kg payload) and Go2 (no payload) at 1\,m/s. Shared uphill and cross-slope limits are 0.20 and 0.50. The corridor construction uses a band with total width 15\% of $L_0$, extending $0.075L_0$ on either side of the shortest route.

Ten endpoint pairs per map, 52 instructions, and two robots give 6,240 requests per method. The 52 instructions comprise 32 familiar (16 singles, 8 pairs, 8 triplets), 8 held-out combinations (4 pairs, 4 triplets), and 12 held-out land-cover instructions (4 per complexity). Training and validation use 30 familiar instructions. Table~\ref{tab:robonav} replaces 80 absent-surface requests with prefer/avoid tests on native vegetation (alpine, dry, low, medium, and high). Context swaps use the original requests. 

\textbf{Baselines.} Uniform all attributes weights normalized attributes equally. LLM Cost Weights prompts GPT-6.2 Astra with the map, embodiment, endpoints, and instruction. PACER generates platform-agnostic costmaps~\citep{mao2025pacer}, and OVerSeeC synthesizes costmaps without an explicit embodiment input~\citep{rana2026overseec}. Our adaptations extract PACER class preferences from Astra costmaps and run OVerSeeC's Astra programs on supplied masks. Each adaptation reuses its routes across embodiments.

\textbf{Controls.} \textbf{PREFER local} trains from scratch for 20 epochs on 960 Jackal banks from two maps, excluding global clauses from targets/Pareto filters with 0.15 distance regularization. Inference retains all clauses and embodiment inputs. \textbf{PREFER local + fixed global} adds 0.15 times each robot's min--max-normalized time/risk densities to this checkpoint's mean-normalized cost over eligible edges. Full \method{} has the inherited training history in Section~\ref{sec:method}. Endpoints, clauses, corridor, slope limits, scoring banks, and explicit-work handling are shared. Shared-context freezes the two calibrated vectors' mean and refits modulation and cost residuals on the original training queries and schedule.

\textbf{Embodiment prediction.} Contexts use 64 rollouts each (two per terrain profile). GRU adaptation uses three epochs, 16 pairs per embodiment, and 12 familiar instructions. On 216 held-out 50\,m trials from unseen Jackal configurations, the decoder achieved a noncompletion Brier score of 0.0336 and 9.76\,s time MAE on 77 completions.

\subsection{Scoring and Benchmark Results}
We report Corridor-Bounded Intent Regret (CBIR) and Response. All methods share a bank $\mathcal B$ of traversable reference routes per map and endpoint pair, scored with the intended embodiment's consequence model. Using the best bank cost $J^*=\min_{\pi\in\mathcal B}J_u(\pi)$ and gap $D=J_u(\pi_0)-J^*$, we score a returned route $\widehat\pi$ with available clauses and $D>10^{-6}$ as
\begin{align}
 \mathrm{CBIR}(\widehat\pi)&=\frac{J_u(\widehat\pi)-J^*}{\max(D,0.05)},\\
 \mathrm{Response}(\widehat\pi)&=\mathbf{1}[J_u(\pi_0)-J_u(\widehat\pi)>0.05D].
\end{align}
Failure earns CBIR~1 and zero Response. Absent surfaces contribute zero regret. If all are absent, only avoidance alone earns Response. At zero gap, preserving the reference outcome earns Response. Degradation uses the 0.05 floor, with CBIR~1 for entering a previously avoided surface. The risk objective uses mean route risk density. Separately, spatial $\mathrm{CVaR}_{90}$ averages the highest tenth of exposures $100(1-\exp[-\int_w \nu(s)\,ds])$ over complete 50\,m windows sampled every metre, where $\nu(s)$ is the risk density along the route.

\newcommand{\preferLocalResult}{Relative to fixed global costs, full \method{} lowers mean CBIR by 0.272 and raises Response by 13.77 percentage points.}
\begin{table}[t]
\centering\scriptsize
\caption{Planning-stage route quality on 6,240 requests per method using full embodiment-specific reference banks, including requests for held-out land cover.}
\label{tab:robonav}
\setlength{\tabcolsep}{1pt}
\resizebox{\columnwidth}{!}{\begin{tabular}{@{}lrrrr@{}}\toprule
Method & CBIR $\downarrow$ & Resp. & $\Delta$Time (\%) & $\mathrm{CVaR}_{90}\downarrow$ \\
\midrule
\shortstack[l]{Uniform all\\attributes} & $0.9985 \pm 1.7480$ & 58.91 & $\mathbf{-10.1} \pm 10.9$ & $44.2 \pm 36.1$ \\[1pt]
LLM Cost Weights & $0.4115 \pm 2.5996$ & 82.68 & $+2.3 \pm 11.5$ & $58.8 \pm 39.4$ \\[1pt]
PACER + Astra & $1.3962 \pm 2.7202$ & 54.23 & $+10.4 \pm 10.9$ & $59.3 \pm 39.7$ \\[1pt]
OVerSeeC + Astra & $2.3599 \pm 7.5856$ & 63.96 & $+43.0 \pm 36.8$ & $73.6 \pm 31.7$ \\[1pt]
\midrule
\method{} local & $0.4651 \pm 3.0505$ & 75.61 & $+53.8 \pm 53.9$ & $58.6 \pm 40.0$ \\[1pt]
\shortstack[l]{\method{} local\\+ fixed global} & $0.2647 \pm 2.7845$ & 80.05 & $+35.6 \pm 34.2$ & $54.4 \pm 40.6$ \\[1pt]
\textbf{\method{}} & $\mathbf{-0.0077} \pm 0.3283$ & \textbf{93.81} & $+5.3 \pm 17.5$ & $\mathbf{40.1} \pm 35.9$ \\[1pt]
\bottomrule\end{tabular}}
\par\vspace{2pt}\begin{minipage}{\columnwidth}\scriptsize
Values are mean $\pm$ SD. Response is a percentage. $\Delta$Time is relative to the shortest route. CVaR$_{90}$ is absolute modeled exposure (0--100) in the worst tenth of 50\,m windows.
\end{minipage}\end{table}

In Table~\ref{tab:robonav}, \method{} achieves mean CBIR $-0.008$, Response 93.81\%, and tail exposure 40.1, versus 0.412, 82.68\%, and 58.8 for LLM Cost Weights. CBIR and Response improve on every map. Held-out land-cover Response is 80/80 versus 78/80. Mean time penalty is higher ($+5.3\%$ versus $+2.3\%$). Uniform saves the most time ($-10.1\%$) with 58.91\% Response.

\subsection{P1. Effect of Embodiment Context}
We scored both contexts' routes with the intended embodiment model and full bank. We bootstrapped endpoint pairs within maps (4,000 resamples), keeping both robots and all instructions together. Both contexts returned all 6,240 routes. Swapping changed 5,514, raised mean CBIR by 0.146 (95\% CI $[0.128,0.166]$), and lowered Response from 93.17\% to 87.96\%. For explicit time or risk requests, it added 32\,s of modeled time or raised mean risk density by 98.7\%, respectively. The original 80 absent-surface requests contributed 40 responses in P1. Their replacements contributed 80 in Table~\ref{tab:robonav}, raising own-context Response from 93.17\% to 93.81\%.

\subsection{P2. When Context Matters}
Both contexts rank the same reference routes. On 1,440 requests combining local clauses with time or risk, mean swap penalty was 0.230 when the top-ranked routes differed and 0.115 when they agreed (95\% CI for the difference $[0.087,0.141]$), supporting P2. Exploratory returned-path overlap (shared directed-edge length over union length) had little association with swap penalty (Spearman $\rho=0.012$, 95\% CI $[-0.043,0.066]$), with opposing trends for Jackal ($0.280$) and Go2 ($-0.162$). Across 60 endpoint pairs, correlations with modeled detour time or risk differences ranged from $-0.22$ to $0.06$. The within-embodiment control in Section~\ref{sec:discussion} will probe the residual penalty.

\subsection{P3. Local and Global Attainment}
On 1,680 mixed local/global requests (including distance or work), the wrong robot context raised mean global CBIR by 0.706 (95\% CI $[0.630,0.782]$), with Jackal/Go2 increases of 0.366/1.045. Mean local CBIR changed by only $-0.00014$ (95\% CI $[-0.00030,-0.00002]$), with median absolute change 0.032. Against robot-specific contexts, the refitted shared-context planner raised global CBIR by 0.516 and lowered local CBIR by 0.045. Thus, robot context matters more for whole-route objectives than terrain preferences in these modeled results. Field drives will test travel time.

\begin{figure*}[!t]
\centering
\includegraphics[width=\textwidth]{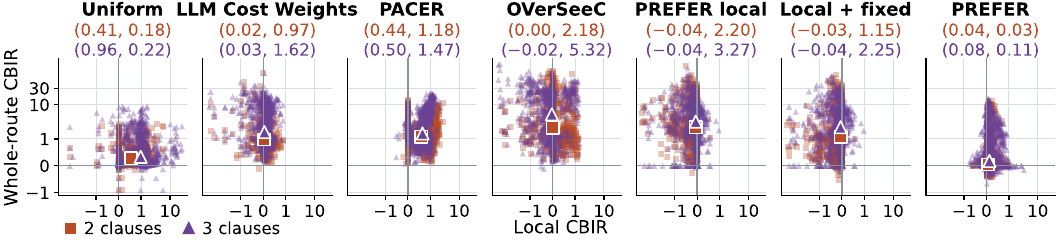}
\caption{Local CBIR (horizontal) and whole-route CBIR (vertical) for 720 two-clause and 960 three-clause mixed requests. Lower values on either axis indicate better attainment. Median pairs (local, whole-route) appear above each panel, with two-clause requests on top. Large squares and triangles mark the respective medians. Panels follow Table~\ref{tab:robonav}. Axes use inverse-hyperbolic-sine scaling.}
\label{fig:local-global-cbir}
\end{figure*}

For two/three-clause mixed requests, median whole-route CBIR was lower with \method{} than LLM Cost Weights (0.03 vs.\ 0.97 and 0.11 vs.\ 1.62), with slightly higher local regret (Fig.~\ref{fig:local-global-cbir}). Full \method{} lowers mean CBIR by 0.272 and raises Response by 13.77 points against the fixed-global control (Table~\ref{tab:robonav}).

\subsection{P4. Route Priorities and Expert Judgments}
\begin{figure}[!t]
\centering
\includegraphics[width=\columnwidth,trim=0 4pt 0 0,clip]{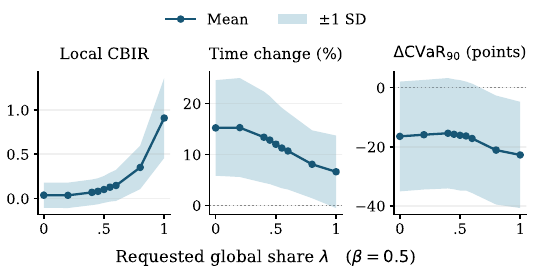}
\caption{Mean $\pm$ SD across 96 matched requests. Local clauses split $1-\lambda$, and time and risk each receive $\lambda/2$. Time and spatial $\mathrm{CVaR}_{90}$ changes are relative to the shortest traversable route.}
\label{fig:selected-lambda-tradeoff}
\end{figure}

With equal time/risk weighting ($\beta=0.5$), we increase $\lambda$. On maps A--D, raising $\lambda$ from 0.40 to 0.60 increased local CBIR from 0.070 to 0.148. Relative to the shortest route, mean time penalty fell from 13.4\% to 10.7\%, and the reduction in tail exposure grew from 15.4 to 17.2 CVaR points (Fig.~\ref{fig:selected-lambda-tradeoff}).

In MuJoCo digital twins of the RoboNav maps (elevation, friction, and roughness), we fixed \emph{prefer forest} and \emph{avoid barren terrain} and switched roughness to time. Jackal's turn-aware predictor, fitted on 35 drives, had 24.4\,s MAE on 15 completed held-out drives (18 attempts). The time clause shortened all 12 paired \method{} drives (Table~\ref{tab:mujoco-paired-intent}).

\begin{table}[t]
\centering\footnotesize
\caption{Jackal drives on 12 endpoint pairs in the map digital twins. Faster counts completed pairs where the time clause shortened the drive. Paired median changes are relative to the roughness-clause drive (left) or the shortest-route drive (right). Terrain changes are in percentage points.}
\label{tab:mujoco-paired-intent}
\setlength{\tabcolsep}{2.1pt}
\begin{tabular}{@{}lrrrrr@{}}
\toprule
 & \multicolumn{2}{c}{Clause switch} & \multicolumn{3}{c}{Compared with shortest} \\
\cmidrule(lr){2-3}\cmidrule(l){4-6}
Method & Faster & $\Delta t$ (s) & $\Delta t$ (s) & Forest (pp) & Barren (pp) \\
\midrule
Uniform all attributes & 0/12 & $0$ & $-3$ & $-3.8$ & $+2.8$ \\
LLM Cost Weights & 1/12 & $+12$ & $+114$ & $+27.6$ & $-4.4$ \\
PACER + Astra & 5/12 & $+2$ & $+43$ & $+9.6$ & $-1.5$ \\
OVerSeeC + Astra & 3/10 & $+88$ & $+560$ & $+42.2$ & $-5.5$ \\
\textbf{\method{}} & \textbf{12/12} & $-$\textbf{73} & $+149$ & $+23.8$ & $-4.0$ \\
\bottomrule
\end{tabular}
\end{table}

\textbf{Expert route rankings.} Ten experts each ranked five anonymized routes on ten of 25 scenarios. Baselines were Uniform all attributes, LLM Cost Weights, PACER, and OVerSeeC. \method{} ranked first in 71/100 judgments. Experts favored lower CBIR in 360/400 comparisons with \method{} and 479/559 between baselines. When only one route in a \method{}--baseline pair met the Response criterion, experts preferred it in 220 of 229 comparisons. P4 will measure perceived improvement during interactive replanning.

\section{Planned Field and Operator Studies}
\label{sec:discussion}

\textbf{Field test.} Six endpoint pairs (two per complexity) span 0.5--1\,km across pavements, roads, grass, and gravel. Complexity progresses from one level surface through surface transitions to repeated transitions with climbs and descents. Endpoints and two terrain-and-time instructions per pair are fixed before inspecting predictions. Each robot drives three routes per instruction, planned with its original context, the other robot's context, and a context recalibrated from independent trials of itself at the same payload and speed. The recalibration control tests sensitivity to calibration samples. The plan comprises 72 drives (36--72\,km), with six balanced drive orders. Pilot trials will establish daily throughput and the collection schedule.

For time-prioritizing requests, P3 tests whether using the other robot's context worsens measured travel time more than terrain-preference satisfaction. For each robot/request, time and terrain-preference costs are scaled by their ranges across the three unassisted completions. Identical values across routes count as no change. We compare the wrong-context increase in scaled time with the clause-weighted increase in scaled terrain costs. We report their difference, time changes in seconds, and terrain shares, averaging within start--goal pairs and resampling pairs to estimate uncertainty. Intervals above zero support P3. Intervals spanning zero are inconclusive. Six pairs limit precision. All attempts contribute completion, intervention, and missing-telemetry counts. Incomplete triplets are excluded from the contrast. Nonpositive contrasts or effects comparable to within-robot swaps weaken P3. Risk claims remain scoped to simulation validation.

\textbf{Operator study.} Ten experts each evaluate six field-map scenarios (two per complexity), rating route--priority alignment from 1 (poor) to 7 (excellent) before and after inspecting predictions and revising priorities. Within-expert mean changes with participant-bootstrap intervals measure perceived improvement. UMUX-LITE~\citep{lewis2013umuxlite} and explanations assess usability and trade-off understanding.

\end{document}